%% file: main.tex
\documentclass[conference]{IEEEtran}
\usepackage{times}

\usepackage{caption}
\renewcommand{\thetable}{\arabic{table}}

\usepackage[numbers,sort&compress]{natbib}
\usepackage{multicol}
\usepackage{amsmath,amssymb}
\usepackage{tabularx}
\usepackage{graphicx}        %
\usepackage{capt-of}         %
\usepackage{float}           %
\usepackage{makecell}        %
\usepackage{booktabs}        %
\usepackage[table]{xcolor}   %
\usepackage{pifont}          %
\newcommand{\cmark}{\textcolor{markgreen}{\ding{51}}}
\newcommand{\xmark}{\textcolor{markred}{\ding{55}}}
\usepackage[bookmarks=true]{hyperref}   %
\usepackage[most]{tcolorbox}
\newtcolorbox{promptbox}[1]{breakable, enhanced, colback=gray!4, colframe=gray!55, boxrule=0.5pt, arc=1pt, left=4pt, right=4pt, top=3pt, bottom=3pt, title=#1, fonttitle=\bfseries\small, coltitle=black, colbacktitle=gray!15, fontupper=\footnotesize}
\usepackage{xcolor}

\usepackage{xspace}
\usepackage{booktabs} 
\usepackage[table]{xcolor}
\definecolor{lightgreen}{RGB}{210,255,210}
\definecolor{groupgray}{RGB}{238,238,238}
\definecolor{markgreen}{RGB}{34,139,34}
\definecolor{markred}{RGB}{200,40,40}
\newcommand{\method}{AgentMimic\xspace}

\begin{document}

\title{\fontsize{22}{25}\selectfont
AgentMimic: Cross-Embodiment Transfer for Humanoid Whole-Body Control with Agentic Weight Editing}

\author{
    Jason Chen$^{*}$ \quad Toan Nguyen$^{*}$ \quad Yue Wang$^{\dagger}$ \quad Daniel Seita$^{\dagger}$\\
    University of Southern California
}

\makeatletter
\let\@oldmaketitle\@maketitle
\renewcommand{\@maketitle}{\@oldmaketitle
  \begin{center}
  \vspace{2ex}
    \includegraphics[width=0.93\textwidth]{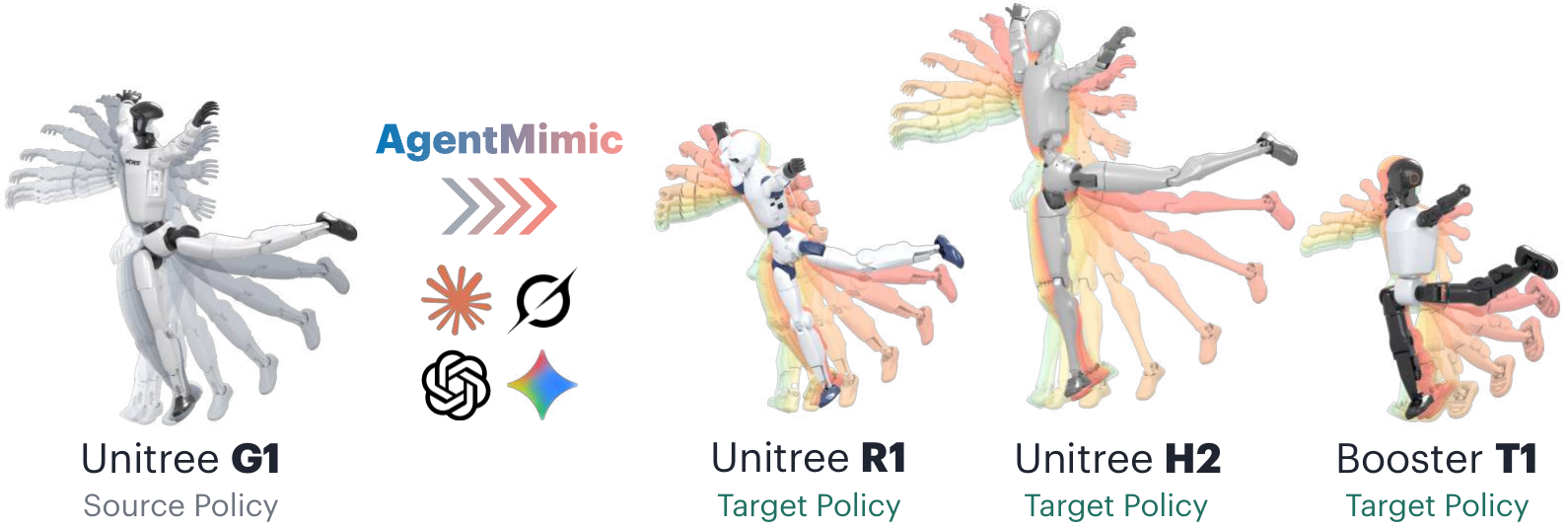}
    \setcounter{figure}{0}
    \captionof{figure}{\textbf{AgentMimic transfers a pretrained whole-body controller to new humanoids.} A controller trained on the Unitree G1 (left) is rewritten by a closed loop of LLM agents to control the Unitree R1, the larger Unitree H2, and the Booster T1 (right) without any gradient-based training. Each robot performs the same reference motion and the trailing copies show its progression over time.}
    \label{fig:teaser}
  \end{center}
  \vspace{-1em}}
\makeatother

\maketitle
\begingroup
  \global\setlength{\skip\footins}{4pt}
  \setlength{\footnotesep}{2pt}
  \let\thefootnote\relax
  \footnotetext{$^{*}$Equal contribution. $^{\dagger}$Equal advising.
  Correspondence: \texttt{jchen567@usc.edu} and \texttt{seita@usc.edu}.}
\endgroup

\begin{abstract}
Whole-body motion tracking enables humanoids to imitate diverse behaviors, yet extending existing trained policies to a new embodiment typically requires substantial retraining with large-scale motion data and compute. We present \method, which transfers a tracking policy pretrained on one humanoid to new humanoids by directly editing its weights, without gradient-based training. Editing the weights does not require GPU training, the original training data, or its training pipeline. Since each edit is derived by reasoning about how the network controls the robot, editing weights enables a greater understanding of the policy rather than treating it as a black box. \method leverages a closed loop of four frontier LLM agents. A network agent inspects the pretrained policy and identifies which weights or layers to modify and whether additional layers are needed. A study agent investigates different parts of the network in simulation to find how the model's internal features control the robot's motion. An edit agent leverages these findings into structured edits. A sim-to-real agent stress-tests the edited policy under control delays and randomized physics, using observed failures to guide subsequent iterations. We use \method to transfer SONIC and SuperMimic, pretrained on the Unitree G1, to the larger Unitree H2 that is substantially different in morphology, scale, and dynamics. Without any training on the H2, \method raises the normalized tracking return of SONIC from 0.16 under direct transfer to 0.80, above policies trained on the H2 such as TRACE (0.76) and SuperMimic (0.71). We further demonstrate transfer to additional embodiments and validate the approach in real-world experiments on the H2. These results suggest that agentic weight editing is a practical alternative to retraining for cross-embodiment humanoid control.
Our project website is available at \textcolor{blue}{\href{https://agentmimic.github.io/}{https://agentmimic.github.io/}}.
\end{abstract}

\IEEEpeerreviewmaketitle

\begin{table*}[t]
  \centering
  \setlength{\tabcolsep}{3pt}
  \begingroup
    \normalsize
    \begin{tabularx}{\textwidth}{l*{4}{>{\centering\arraybackslash}X}}
  \toprule
  Method & \makecell{New robot without\\training from scratch} & \makecell{No training on\\new robot} & \makecell{No GPU training} & \makecell{Change-by-change\\record} \\
  \midrule
  SONIC \cite{luo2025sonic} & \xmark & \xmark & \xmark & \xmark \\
  SuperMimic \cite{liao2026supermimic} & \xmark & \xmark & \xmark & \xmark \\
  GMT \cite{chen2025gmt} & \xmark & \xmark & \xmark & \xmark \\
  BeyondMimic \cite{liao2025beyondmimic} & \xmark & \xmark & \xmark & \xmark \\
  XHugWBC \cite{xue2026xhugwbc} & \cmark & \cmark & \xmark & \xmark \\
  Any2Any \cite{yang2026any2anyefficientcrossembodimenttransfer} & \cmark & \xmark & \xmark & \xmark \\
  TRACE \cite{lan2026traceefficienttransferlearning} & \cmark & \xmark & \xmark & \xmark \\
  \midrule
  \rowcolor{lightgreen}
  \textbf{\method (Ours)} & \cmark & \cmark & \cmark & \cmark \\
  \bottomrule
  \end{tabularx}
  \endgroup
  \caption{\textbf{Comparison with Whole-Body Controllers.} Single-robot controllers must be trained again for every new robot, multi-robot controllers require large-scale training across many bodies, and transfer methods still train on the new robot. \method transfers a pretrained controller to a new robot without GPU training and explains each change it makes.}
  \label{tab:wbc_comparison}
\end{table*}

\section{Introduction}
Humanoid robots have recently shown promising capabilities in operating in human environments where they must navigate through
difficult terrain \cite{HumanoidLocomotion2024,videomimic,he2026humanoid,yang2026omniretarget} and manipulate
everyday objects \cite{he2024omnih2o,fu2024humanplus,zhang2025falcon}. This has mainly been accomplished through a two-stage process. An action model produces high-level commands \cite{wei2026psi0,nvidia2026gr00t2,yang2025egovlalearningvisionlanguageactionmodels,liu_opt2vla} and a whole-body controller (WBC) that turns these actions into stable motion \cite{liao2025beyondmimic,chen2025gmt,luo2025sonic,liao2026supermimic,xie2025kungfubot,zeng2026scaling,holosomatracker}. Motion tracking WBCs also enable whole-body teleoperation~\cite{ze2026twist2}, which provides the demonstrations used to train these action models. These controllers are typically trained for a single embodiment using large datasets of human motions \cite{harvey2020robust,bones2026seed,lin2023motionx,mahmood2019amass}. Their observation and action spaces, as well as the learned control strategies, are closely tied to the target robot’s kinematic structure and dynamics, limiting direct transfer to other humanoids. Existing approaches address this by training a separate controller for each robot, jointly training a policy across multiple embodiments \cite{ai2025towards,xue2026xhugwbc,li2026mimicallstructuredembodimentconditioning}, or adapting a pretrained policy through additional training \cite{yang2026any2anyefficientcrossembodimenttransfer}. Training from scratch discards useful information about what the pretrained policy has already learned about
controlling a robot. Training one policy across many embodiments mostly targets
locomotion and requires retraining the shared model to add or fix any single robot.
Adapting an existing policy with additional training still relies on a per-step reward
and gradient updates that change the policy in ways that are hard to explain. 
Hardware failures are therefore difficult to tie to specific changes, which limits the reuse of insights across robots.

We propose AgentMimic, which addresses these issues by leveraging the knowledge already encoded in a pretrained WBC about how a humanoid balances and coordinates its body.
We hypothesize that many of the
failures when transferring it to a new embodiment come from physical differences between robots such as leg lengths or mass distributions. Similar to ideas that have been used to change model behavior through weight arithmetic
\cite{ilharco2023editingmodelstaskarithmetic},
these mismatches can be corrected directly in the weights. LLMs are well suited to this as
they have been shown to explain the inner workings of a neural network
\cite{shaham2024multimodal}, read and write the
weights of small neural networks directly \cite{takehi2026weightspace},
and can repair how a robot policy grounds instructions by editing a small part of its
weights \cite{zhang2026llmsdebugrobotsediting}. We use AgentMimic that organizes agents into a closed loop to transfer SONIC \cite{luo2025sonic} and SuperMimic \cite{liao2026supermimic} from the Unitree G1 to the Unitree H2 and R1. We also deploy the edited SONIC policy on a real H2. See Figure~\ref{fig:teaser} for an illustration. 

To summarize, we make the following contributions:
\begin{itemize}
    \item We show that a pretrained whole-body tracking policy can be transferred to a new
    humanoid by editing its weights without gradient-based training, and we validate the
    edited policy on 67{,}953 motions.
    \item We introduce a closed loop of agents that study a policy, edit its weights, and refine the edits based on failures. %
    \item We show that edited policies match or exceed policies trained on the target robot for two whole-body controllers and two humanoids, and we deploy an edited policy on a real H2.
\end{itemize}

\section{Related Work}
\textbf{Cross-Embodiment Humanoid Control.}
Whole-body controllers are usually trained with reinforcement learning on human motion retargeted to a single robot \cite{araujo2025gmr,chen2025gmt,liao2025beyondmimic,luo2025sonic}, so their references and learned dynamics are embodiment-specific. Retargeting a reference motion addresses kinematic differences, but the controller must also accommodate differences in mass distribution, actuator strength, and balance. Prior work on cross-embodiment control follows two directions. The first trains a single policy over multiple embodiments, and generalization improves with the number of training bodies \cite{xue2026xhugwbc, li2026mimicallstructuredembodimentconditioning,ai2025towards}. Such policies mainly address locomotion and require retraining the shared model to add or fix any single robot. The second direction adapts a pretrained controller to the target robot, such as Any2Any~\cite{yang2026any2anyefficientcrossembodimenttransfer} and TRACE~\cite{lan2026traceefficienttransferlearning}. Although adaptation preserves the pretrained prior, it still requires reinforcement learning with a task reward and provides no explanation of the resulting changes. In contrast, \method transfers a pretrained controller without gradient-based training through edits that are individually interpretable and testable.

\begin{figure*}[t]
  \centering
  \includegraphics[width=\textwidth]{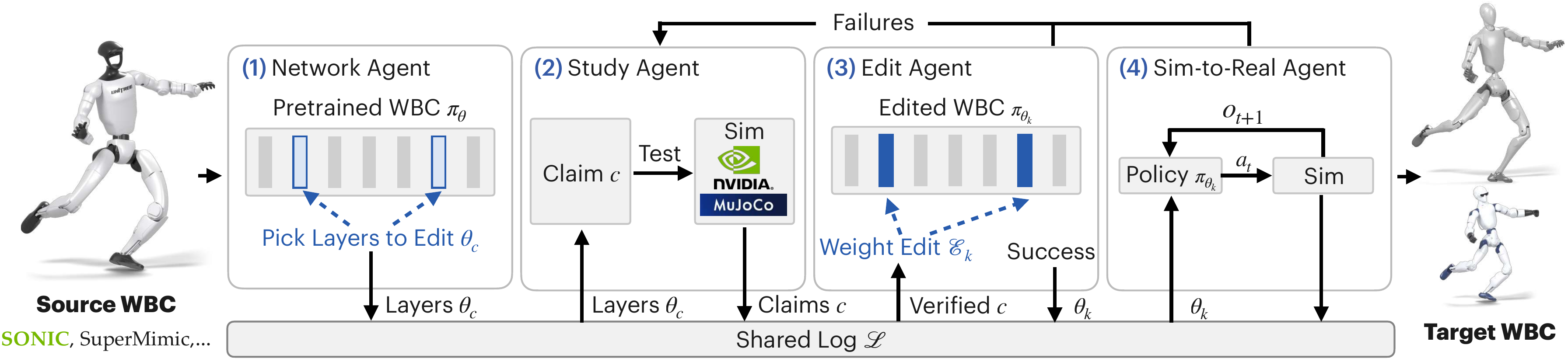}
    \caption{\textbf{Method Overview.} AgentMimic transfers a pretrained whole-body controller (WBC) such as SONIC or SuperMimic from a source robot to a new target robot by editing its weights without any gradient-based training. \textbf{(1) Network Agent}: The pretrained WBC $\pi_\theta$ is first inspected, and the existing layers $\theta_c$ that may be edited and the points where new layers may be inserted are selected. \textbf{(2) Study Agent}: Claims $c$ about how these layers control the robot are proposed and tested in simulation (MuJoCo~\cite{todorov2012mujoco}), and a claim is verified only if its predicted effect is observed. \textbf{(3) Edit Agent}: In each round $k$, verified claims are turned into a weight edit $\mathcal{E}_k$, and the edited WBC $\pi_{\theta_k}$ with $\theta_k = \mathcal{E}_k(\theta_{k-1})$ is kept only if it is better than the current one. \textbf{(4) Sim-to-Real Agent}: The edited policy is rolled out in a closed loop under randomized physics and control delay. Rejected edits and falls are returned to the study agent as new claims, and all agents read from and write to a shared log $\mathcal{L}$. The accepted edits form the released WBC $\pi_{\theta'}$ for the target robot.}
  \label{fig:method}
    \vspace{-1.5em}
\end{figure*}

\textbf{Agentic Robotics.}
LLM-based agents increasingly generate robot policies and automate their improvement through execution feedback. Code as Policies~\cite{liang2023code} generates executable programs that compose perception and control APIs, while more recent approaches generate and check code during execution~\cite{2026amp}, refine computation graphs with multiple coding agents~\cite{chen2026gap}, or build reusable skill libraries~\cite{lu2026aspire}. Beyond policy generation, Eureka~\cite{ma2024eureka} automates reward design for reinforcement learning, and DrEureka~\cite{ma2024dreureka} additionally designs domain randomization distributions for sim-to-real transfer. ENPIRE~\cite{xiao2026enpireagenticrobotpolicy} and SimEX~\cite{hu2026simex} extend agent-driven experimentation to real-world policy improvement and simulation-guided skill development. These approaches establish execution feedback as a useful basis for refining policy programs and learning pipelines. \method applies this principle directly to the weights of a pretrained whole-body controller, using agents to propose and validate edits in closed-loop simulation without gradient-based training.

\textbf{LLM Weight Editing.}
Model editing changes neural networks through targeted weight updates \cite{meng2023memit,fang2025alphaedit} or arithmetic on fine-tuned weight differences \cite{ilharco2023editingmodelstaskarithmetic}. Related tools explain and steer VLA models through internal representations \cite{swann2026sparse,buurmeijer2026observingcontrollingfeaturesvisionlanguageaction}. Weight-space programming uses LLMs to directly rewrite network weights without gradient descent \cite{takehi2026weightspace}. Weight-space programming has been explored for language-model adaptation~\cite{skianis2026weight}, robust visual recognition~\cite{li2026weightcode}, and vision-language model repair \cite{aluguvelly2026weight}. In robotics, weight-space programming has been explored for repairing
instruction grounding~\cite{zhang2026llmsdebugrobotsediting,abbas2026distilling}, correcting manipulation failures~\cite{coelho2026sparks},
and adapting neural steering controllers to changed vehicle dynamics~\cite{oksanen2026weight}. \method continues this line of work for cross-embodiment humanoid whole-body control by using simulation feedback to guide and validate weight edits that compensate for differences in robot morphology and dynamics.

\begin{figure*}[t]
  \centering
  \includegraphics[width=\textwidth]{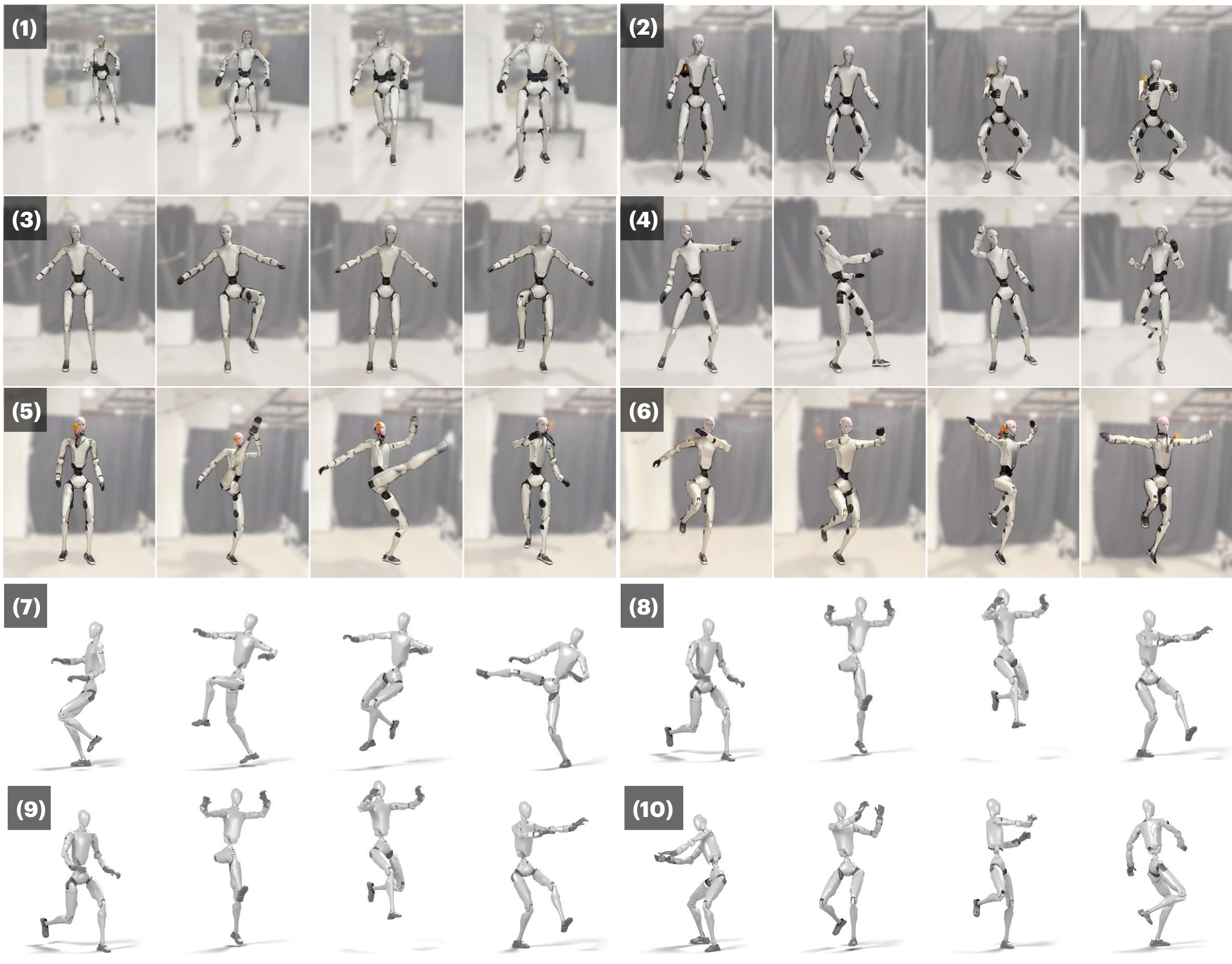}
    \caption{\textbf{Real-World and Simulated Motions on the Unitree H2.} The SONIC policy edited by \method controls a physical Unitree H2 (top) and the H2 in simulation (bottom). In real, the H2 performs \textbf{(1)} walking toward the camera, \textbf{(2)} a deep squat, \textbf{(3)} single-leg balance with each leg lifted in turn, \textbf{(4)} dancing, \textbf{(5)} a high kick with the leg raised above the head, and \textbf{(6)} single-leg hops with the other knee tucked. In simulation, it performs more dynamic motions that were not used for tuning: \textbf{(7)} a humanoid skipping with a leg switch in the air into a roundhouse kick, \textbf{(8)} a running leap with both feet off the ground, \textbf{(9)} a baseball pitch with a high leg lift and a release in a deep lunge, and \textbf{(10)} a fast spin on one foot with the knee tucked. Keyframes progress from left to right.
      }
  \label{fig:realworld}
  \vspace{-1.5em}
\end{figure*}

\section{Problem Statement}
We consider a whole-body controller (WBC) $\pi_\theta$ pretrained on a source robot. At each step $t$, the WBC maps an observation $o_t$ and a goal $g_t$ read from a reference motion to target joint positions $a_t = \pi_\theta(o_t, g_t)$. The observation $o_t$ contains past joint positions and velocities, base angular velocity, and previous actions. Our goal is to control a target robot with different dynamics using the same WBC, with observations and actions matched to the source robot by joint name. We measure the WBC on the target robot with the tracking return $J(\theta) = \mathbb{E}[\sum_{t=0}^{T-1} r_{t+1}]$, where $r_{t+1}$ is a motion-tracking reward and $T$ is the step at which the robot falls or the motion ends. We seek an edit $\mathcal{E}$ that maps the pretrained weights to new weights $\theta' = \mathcal{E}(\theta)$ and maximizes $J(\mathcal{E}(\theta))$. The edit changes only a small set of existing layers $\theta_c \subset \theta$ and may insert new layers, so $\theta'$ can have more layers than $\theta$. All weights are written directly.

\section{Method}
Unlike retraining, the edit $\mathcal{E}$ is not computed by gradient descent on $J$ and is instead written directly by agents. \method organizes four LLM agents into a closed loop that edits the weights of a pretrained WBC $\pi_\theta$ for a target robot (Figure~\ref{fig:method}). The agents communicate through a shared log $\mathcal{L}$ that records the
layers chosen for editing, every claim with its prediction, test and result, every edit, and every failure observed in
simulation. Each agent reads the log before it acts and writes its findings back, so that each step builds on tested results. Appendix~\ref{app:prompts} lists the prompts of every agent.

\textbf{Network Agent.}
The network agent decides which parts of $\pi_\theta$ may change. It inspects the architecture and the role of each layer, selects the set of existing layers $\theta_c$ that the other agents are allowed to edit, and decides where new layers may be inserted. The aim is to make the smallest changes but still give the target robot every capability of the source robot. A few weights may be enough for one transfer, while another may require a whole layer to change or a new layer to be inserted, in which case all of its weights are written directly. The selected layers $\theta_c$ and the insertion points are recorded in $\mathcal{L}$, and the study agent can request a larger set when its findings show that $\theta_c$ is too small. The network agent is essential in ensuring that \method is applicable to any WBC, as they have different architectures. For example, SONIC encodes a reference motion into a latent token that is decoded into actions, and SuperMimic maps the reference and the robot state directly to actions. A fixed choice of layers would therefore apply to only one architecture. Keeping all other weights frozen also preserves the information learned from the pretrained policy.

\textbf{Study Agent.}
The study agent finds out how the layers in $\theta_c$ control the motion of the robot. It proposes claims $c$ about
the network, such as how an input is used or how an output responds to a change in the robot state. Before each test,
the claim is written to $\mathcal{L}$ together with the measured outcome it predicts, such as the expected change in the
number of falls. The prediction is fixed before the test is run, so a verified claim shows that the agent understood the network in advance. The claim is then tested in simulation and is marked as verified only if the predicted effect appears and is
larger than the variation across repeated runs. Claims that fail are kept as refuted results in the log, and several study agents are run in parallel to test many claims at once.

\textbf{Edit Agent.}
The edit agent turns verified claims into a weight edit $\mathcal{E}_k$ that changes only the layers in $\theta_c$ and may insert new layers. Each edit is a short program that takes the current best weights $\theta_{k-1}$ and returns the edited weights $\theta_k = \mathcal{E}_k(\theta_{k-1})$, starting from $\theta_0 = \theta$. The edit is written as an explicit operation on the weights and does not use gradients. Each edit also lists the verified claims it is based on, so that a failed edit points to the claims that must be tested again. The edited WBC $\pi_{\theta_k}$ is evaluated on the tuning motions and is kept only if it improves on the current best without making any other metric worse. A rejected edit is returned to the study agent, which tests the claims it relied on again under conditions closer to the target robot. The released WBC applies the $K$ kept edits in turn, so $\theta' = \mathcal{E}(\theta)$ with $\mathcal{E} = \mathcal{E}_K \circ \cdots \circ \mathcal{E}_1$.

\textbf{Sim-to-Real Agent.}
The sim-to-real agent tests whether an accepted edit works with domain randomization. It rolls out $\pi_{\theta_k}$ in a closed loop on the target robot under randomized friction, mass, joint offsets, external pushes and sensor noise, and under control delay. The edited WBC and the current release are compared on the same randomized worlds, and candidates are also checked on a second H2 model from TRACE~\cite{lan2026traceefficienttransferlearning} whose ankles are driven through closed linkages instead of directly at the joints. The agent may adjust the weights and the joint stiffness and damping of the target robot, and any gain change is reported as such. The falls it observes are written to $\mathcal{L}$ and become new claims for the study agent in the next round. This agent ensures that the edited policy can be deployed on the real robot. The failures it finds also give the study agent a concrete starting point for the next round, so that the loop does not spend effort searching for new edits without a clear source of error.

\begin{figure*}[t]
  \centering
  \includegraphics[width=\textwidth]{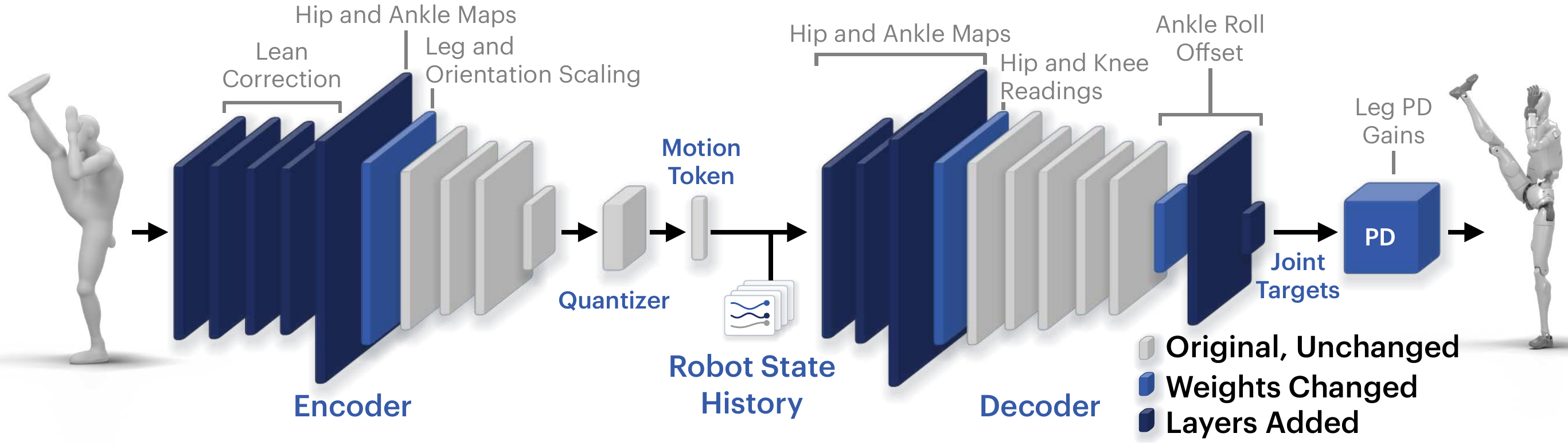}
    \caption{\textbf{Weight Edits of the Final SONIC Controller for the Unitree H2.} The encoder turns the reference motion into a motion token, and the decoder maps the token and the robot state history to joint targets for the PD controller. Grey layers are unchanged, blue layers have changed weights, and navy layers were added by the agents. The added layers correct the lean of the reference, map the hip and ankle joints between the two robots, and offset the ankle roll, and the leg PD gains are also changed. Only 7.1\% of the original weights are changed.}
  \label{fig:edits}
    \vspace{-1.5em}
\end{figure*}

\begin{table}[t]
  \centering
  \setlength{\tabcolsep}{3pt}
  \resizebox{\columnwidth}{!}{%
  \begin{tabular}{lccccccc}
  \toprule
   & \multicolumn{4}{c}{Body} & \multicolumn{2}{c}{Root} & \\
  \cmidrule(lr){2-5}\cmidrule(lr){6-7}
  Method & Pos. & Ori. & Lin. Vel. & Ang. Vel. & Pos. & Ori. & Return \\
  \midrule
  SONIC Direct Transfer   & 0.250 & 0.126 & 0.125 & 0.143 & 0.043 & 0.122 & 0.162 \\
  Any2Any      & 0.648 & 0.412 & 0.494 & 0.562 & 0.085 & 0.312 & 0.503 \\
  Single LLM Agent        & 0.874 & 0.613 & 0.652 & 0.747 & 0.125 & 0.423 & 0.687 \\ %
  SuperMimic    & 0.873 & 0.604 & 0.681 & 0.791 & 0.125 & \textbf{0.463} & 0.708 \\
  TRACE         & 0.917 & 0.675 & 0.739 & 0.801 & 0.228 & 0.431 & 0.758 \\
  \midrule
  \rowcolor{lightgreen}
  \textbf{\method (Ours)} & \textbf{0.925} & \textbf{0.705} & \textbf{0.790} & \textbf{0.845} & \textbf{0.255} & 0.455 & \textbf{0.795} \\
  \bottomrule
  \end{tabular}}
  \caption{\textbf{Tracking Results in Sim.} Per-term tracking rewards and normalized return on the H2 (higher is better). The metrics are defined in Appendix~\ref{app:return}. Any2Any, SuperMimic, and TRACE are trained on the H2, while all other methods use no training on the target robot. Each baseline is described in Section~\ref{sec:baselines}.}
  \label{tab:main}
  \vspace{-2em}
\end{table}

\section{Evaluation}
We transfer SONIC \cite{luo2025sonic} and SuperMimic \cite{liao2026supermimic}, both pretrained on the Unitree G1, to
the larger and heavier H2. The agents run on Claude Sonnet 5.5 and Claude Opus 5.5, and when edits stop improving, they
continue with Claude Fable 5.2 at a higher reasoning effort. All edits are made using a tuning set of 190 motion clips from LaFAN1
\cite{harvey2020robust} and AMASS \cite{mahmood2019amass}. All simulation experiments use MuJoCo \cite{todorov2012mujoco}. The final policies are evaluated once on a held-out
test set of 67,953 motions, which the agents never observe during editing. Each motion is evaluated under nominal and
randomized physics, and we evaluate the normalized tracking return from SuperMimic's reward metrics
\cite{liao2026supermimic}.

\subsection{Simulation Baselines}
\label{sec:baselines}
We compare \method against two baselines that use no training on the H2, SONIC Direct Transfer and a Single LLM Agent variant of our method, and against three policies trained on the H2 with gradient-based learning.

\begin{itemize}
    \item \textbf{SONIC Direct Transfer}: Runs the released SONIC policy \cite{luo2025sonic} on the H2 by mapping each joint to the H2 joint with the same name. The two H2 head joints have no similar G1 joints, so they stay fixed.
   \item \textbf{Any2Any \cite{yang2026any2anyefficientcrossembodimenttransfer}}: Aligns the kinematics of the two robots and then trains low-rank updates of SONIC with reinforcement learning on the H2.
   \item \textbf{Single LLM Agent}: \method with one LLM agent in place of the multi-agent harness.
    \item \textbf{SuperMimic}: SuperMimic \cite{liao2026supermimic} trained from scratch on the H2 with
    our tuning set and the released training settings. We report the mean over three seeds.
    \item \textbf{TRACE \cite{lan2026traceefficienttransferlearning}}: Adapts SONIC from the G1 to the H2 by training its encoder with distillation and its decoder with reinforcement learning on the target robot.
    \item \textbf{\method (Ours)}: Our method, which leverages agents to edit the weights of the G1 policy.
\end{itemize}

\begin{figure*}[t]
  \centering
  \includegraphics[width=\textwidth]{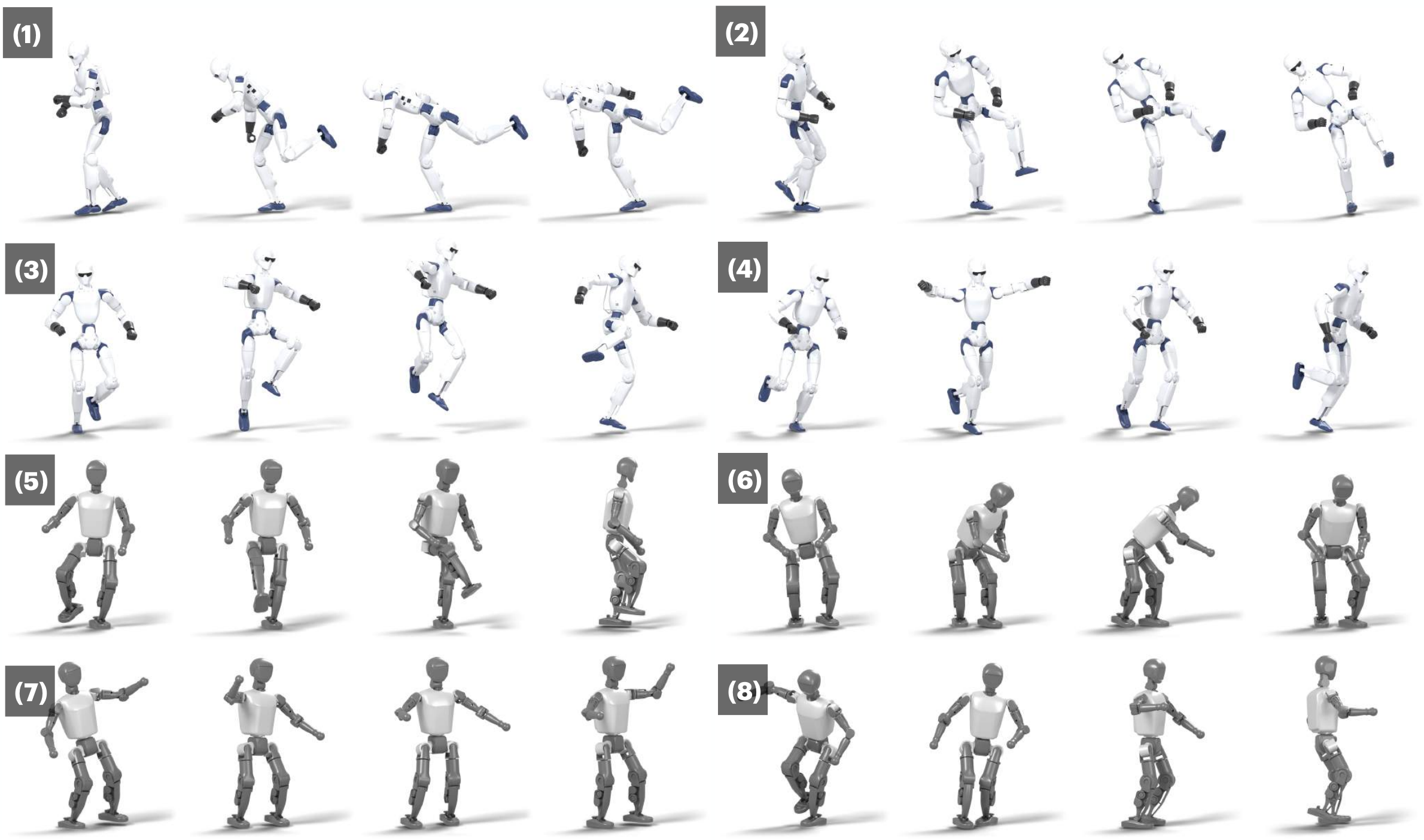}
    \caption{\textbf{Simulated Motions on the Unitree R1 and the Booster T1.} The SONIC policy edited by \method controls the Unitree R1 (top) and the Booster T1 (bottom) in simulation. None of these motions were used for tuning. The R1 performs \textbf{(1)} a back kick with the leg extended behind at hip height, \textbf{(2)} a turning step into a front kick, \textbf{(3)} a humanoid skipping with both feet in the air into a roundhouse kick, and \textbf{(4)} a dance with a heel flick, wide arm swings and a knee lift. The T1 performs \textbf{(5)} a forward leg swing into a quarter turn, \textbf{(6)} a twisting crouch into a low reaching strike, \textbf{(7)} an arm dance with the arms raised and spread, and \textbf{(8)} a fast turn on the spot. Keyframes progress from left to right.}
  \label{fig:r1_t1}
    \vspace{-1.0em}
\end{figure*}

\subsection{Simulation Results}
Table~\ref{tab:main} reports the tracking results on the H2. Direct transfer of SONIC fails on most motions and reaches a normalized return of only 0.162, so the G1 policy cannot control the H2 without changes. \method raises the return to 0.795 without any training on the H2. It also exceeds the three policies trained on the H2, Any2Any (0.503), SuperMimic (0.708) and TRACE (0.758), and is best on five of the six tracking terms. Relative to TRACE, the strongest baseline, the largest gains are in body linear velocity (+0.051) and body angular velocity (+0.044), which suggests the edited policy follows the speed of the reference motion more closely. SuperMimic keeps a small edge in root orientation. Figure~\ref{fig:realworld} (bottom) shows the edited policy on motions in simulation, including a running leap and a fast spin.

The remaining falls of \method are concentrated in a few motions, and most motions in the validation set never fall. Falls are most frequent on jumps (31\% of rollouts), fighting (20\%) and running (20\%), and rare on walking (2\%) and dancing (3\%). Most of these failures occur when the robot stands on one leg with a deeply bent knee. The ankle pitch torque of the stance leg reaches its limit and the leg collapses. Doubling the ankle pitch torque limit in simulation reduced falls on the six hardest of these motions from 22 to 2 of 48 rollouts. These failures are therefore likely caused by the torque limit of the robot and not by the policy.

We also analyze the edits the agents made to SONIC and how the agents arrived at them. Figure~\ref{fig:edits} shows every edit in the final H2 controller. Each investigation starts from a claim with a testable prediction, is tested in closed-loop simulation, and ends in a kept edit or a refuted claim that helps the next claim. Only 7.1\% of the original weights are changed, and most original layers are kept unchanged.
\begin{itemize}
    \item \textbf{Lean Correction.} Four inserted encoder layers shift the reference root orientation 0.15 rad backward when the H2 stands on one foot, leans forward over it, and the reference moves slowly. The gating signal is computed from the robot's own joint positions. This reduced falls on the validation motions from 114 to 101 of 1,800 rollouts.
    \item \textbf{Hip and Ankle Maps.} The agents found that the hip-pitch axis of the H2 is inclined by 30 degrees relative to that of the G1, and that the two robots chain the ankle pitch and roll joints in opposite order along the leg. Nonlinear kinematic maps between the hip and ankle joints of the two robots are implemented as layers inserted at the encoder input, the decoder input and the decoder output. They are fitted by least squares on joint configurations sampled from the two robot models and not on motion data. The ankle map raised the success rate from 90.3\% to 91.7\%.
    \item \textbf{Leg and Orientation Scaling.} SONIC's encoder reads future frames of the reference motion. On the H2, the leg joints reached only 76\% of the reference joint amplitude. The agents predicted that scaling up the leg reference inputs in the first encoder layer would close this gap. Instead, falls increased from 207 to 276. Scaling them down by a factor of 0.8 lowered falls to 190, and a similar factor is kept in this layer together with a rescaled root orientation input.
    \item \textbf{Hip and Knee Inputs.} Before the nonlinear maps, the agents predicted that the inclined hip axis would cause falls on squats and lunges but not on walking, which a test largely confirmed. Mapping the hip coordinates between the two robots only in the last decoder layer did not help, because the first decoder layer still received the hip joint positions in the inclined H2 axes. Mapping them in both layers reduced the fall rate from 22.9\% to 7.8\%, and the edited hip and knee input weights of the first decoder layer remain in the final controller.
    \item \textbf{Ankle Roll Offset.} The agents added a constant offset of 0.06~rad to the ankle-roll target joint positions through the bias of the last decoder layer, with opposite signs for the two legs. This reduced falls on the tuning motions. When the same offset was hidden from the previous action observed by the policy, it no longer helped, so the gain comes from the decoder reacting to the offset in its own action history.
    \item \textbf{Leg PD Gains.} The stiffness and damping (PD gains) of the leg joints are scaled for dynamic similarity with the G1 from the mass and length ratios of the two robots. This is the only change outside the network weights and is reported as a gain change.
\end{itemize}

\subsection{Real-World Results}
We deploy the edited SONIC policy on a physical Unitree H2. Figure~\ref{fig:realworld} shows the robot performing dynamic real-world motions. We run different motions on the real robot. These motions test the parts of the transfer that are most sensitive to the differences between the two robots, such as the inclined hip-pitch axes and the larger body mass. We evaluate the baselines only in simulation to get statistically significant results while avoiding damage to the hardware. This follows prior work such as SuperMimic \cite{liao2026supermimic}, which compares against baselines in simulation and deploys only its own controller on the real robot.
\section{Additional Experiments}
We conduct additional studies in simulation to answer the following questions.

\begin{figure}[t]
  \centering
  \includegraphics[width=\columnwidth]{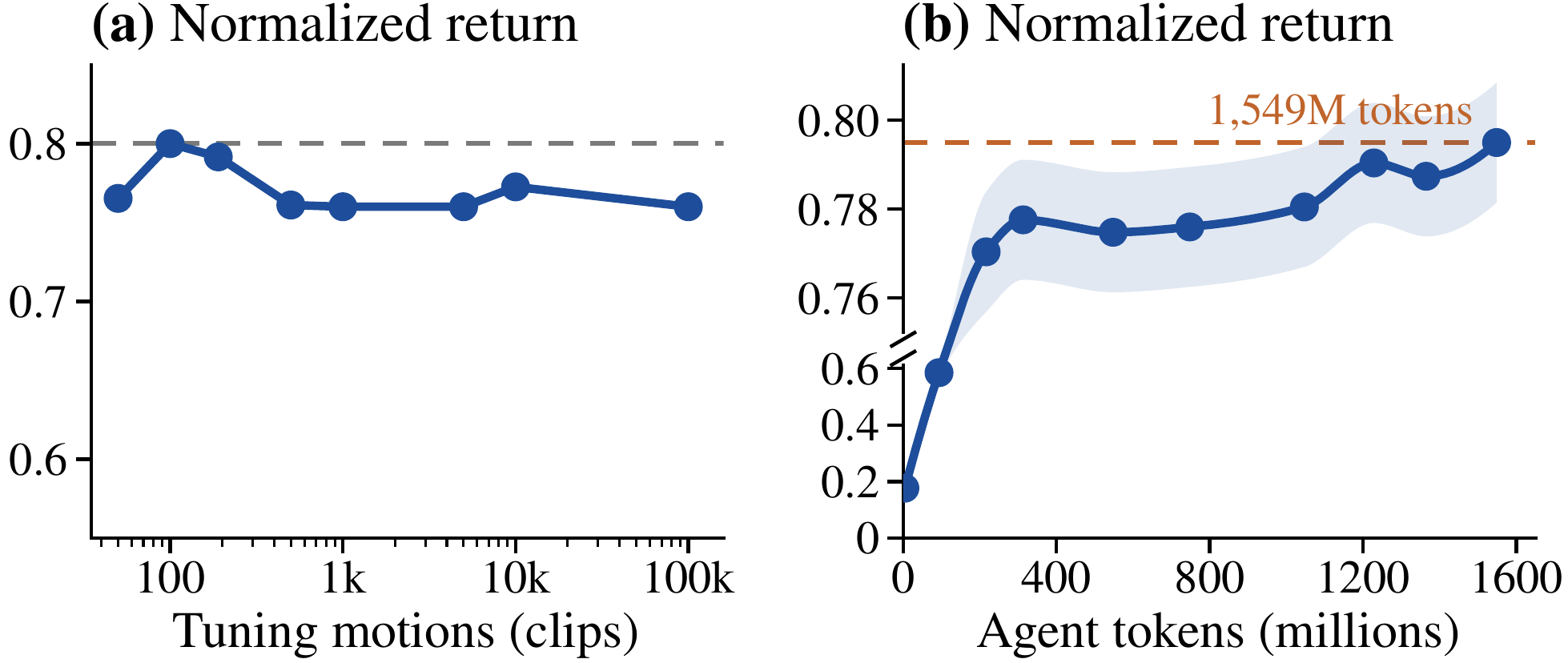}
    \caption{\textbf{How AgentMimic scales with tuning data and agent tokens.} Both graphs
      report the normalized return of the edited controller on H2.
      \textbf{(a)} Return against the number of tuning motion clips. The dashed line marks the best return. \textbf{(b)} Return against the tokens used by the
      agents, from direct transfer to the final controller. The
      y-axis in (b) is compressed below the break.}
  \label{fig:ablation}
  \vspace{-1em}
\end{figure}

\textbf{(1) How much motion data does \method need to transfer a policy?}
We vary the number of motion clips the agents use for tuning from 50 to 100k and
evaluate each policy on the same validation set. As shown in Fig.~\ref{fig:ablation}(a), the normalized return stays nearly flat as the data grows.
We hypothesize that the edits correct a mismatch between the two robots that is shared
by all motions, so a small set of clips is enough to find and verify them. Beyond this
point, the return is limited by the pretrained policy and agent capabilities rather than by data. \method needs far less motion data than baselines that retrain on large motion
datasets. For comparison, TRACE trains on 10M motion frames.

\begin{table}[t]
  \centering
  \setlength{\tabcolsep}{4pt}
  \resizebox{\columnwidth}{!}{%
  \begin{tabular}{llc}
  \toprule
  Chosen by & Editable layers & Falls $\downarrow$ \\
  \midrule
  --            & None (unedited SONIC)                & 1672 / 1800 \\
  Human         & Add layer after the decoder        & 0144 / 1800   \\
  Human         & First and last decoder layers        & 0122 / 1800 \\
  Human         & Encoder input and decoder            & 0093 / 1800    \\
  \rowcolor{lightgreen}
  Network agent & Selected decoder inputs and outputs  & 0062 / 1800   \\
  \bottomrule
  \end{tabular}}
  \caption{\textbf{Effect of the Network Agent.} Falls of the edited SONIC policy on the H2 over 1,800 validation
  rollouts for each edit space. The network agent selects its edit space automatically, while the other edit spaces
  are fixed by hand.}
  \label{tab:network_agent}
\end{table}

\textbf{(2) How much does the network agent contribute to the harness?}
We run an ablation that removes the network agent, so the editable layers of the SONIC policy are chosen by hand, and count falls over 1,800 validation rollouts on the H2. Unedited SONIC falls in 1,672 rollouts. Adding a layer after the decoder gives 144 falls, editing the first and last decoder layers gives 122, and editing the encoder input with the decoder gives 93. The edit space selected by the network agent gives the fewest falls (62). Falls are defined in Appendix~\ref{app:return}.

\textbf{(3) Can \method transfer other existing humanoid policies to a new embodiment?}
HuGe~\cite{liu2026huge} is a VLA that outputs SONIC latent tokens, which the SONIC G1 decoder turns into joint targets. Since its weights are not released, we train it on G1 data only with its public training recipe. We keep HuGe frozen, replace only this decoder with the H2 decoder from a decoder-only \method edit, and run HumanoidArena~\cite{wang2026humanoidarena} tasks on the H2. The encoder is not used here because HuGe produces the motion tokens directly. Averaged over two HumanoidArena tasks, football and door opening, the VLA succeeds in 65.0\% of episodes on the G1 with the original SONIC decoder and in 25.0\% on the H2 with our edited decoder. This suggests a promising way to move existing humanoid policies to new robots by adapting only the decoder of the whole-body controller. Much of the remaining gap likely comes from how different the H2 arms and hands look in the camera view, and simple fixes such as masking the arms out of the image may help. As this is outside our scope, we only test the naive decoder swap.

\textbf{(4) How does policy performance scale with the agents' token usage?}
We track the normalized return of the edited policy on the H2 as the agents use more
tokens, from direct transfer to the final release. As shown in
Fig.~\ref{fig:ablation}(b), the return rises sharply at first and then keeps improving slowly. Direct transfer reaches 0.16. Early edits correct the main mismatch between the two robots and raise the return to 0.77 within 216M tokens. Later edits add smaller but steady gains as the return keeps climbing through the rest of the run and does not fully plateau. The final policy reaches 0.795 after 1,549M tokens. Most of the improvement therefore comes from the first 14\% of the tokens, while the
continued upward trend suggests that a larger budget could improve the policy further.

\begin{table}[H]
\centering\small
\begin{tabular}{lc}
\toprule
Method & Norm.\ return $\uparrow$ \\
\midrule
SONIC, direct transfer & 0.432 \\
SuperMimic, trained on R1 & 0.695 \\
\rowcolor{lightgreen} \method & \textbf{0.725} \\
\bottomrule
\end{tabular}
\caption{\textbf{Transfer of SONIC to the Unitree R1.} Normalized return. SONIC trained on the G1 is transferred to the Unitree R1. Direct transfer runs the G1 controller with joints mapped by name.}
\label{tab:r1}
\end{table}

\begin{table}[H]
\centering\small
\begin{tabular}{lc}
\toprule
Method & Norm.\ return $\uparrow$ \\
\midrule
SuperMimic, direct transfer & 0.122 \\
SuperMimic, trained on H2 & 0.708 \\
\rowcolor{lightgreen} \method & \textbf{0.781} \\
\bottomrule
\end{tabular}
\caption{\textbf{Transfer of Another Controller to the Unitree H2.} Normalized return. SuperMimic trained on the G1 is transferred to the Unitree H2. Direct transfer runs the G1 controller with joints mapped by name.}
\label{tab:supermimic}
\end{table}

\textbf{(5) Does \method transfer to embodiments other than the H2, such as the Unitree R1 and Booster T1?}
We apply \method to the Unitree R1 with the same agents and rules used for the H2. The R1 differs from the G1 in its proportions and joint layout. Table~\ref{tab:r1} reports the normalized return on held-out test motions. Direct transfer of SONIC reaches 0.432 on the R1. AgentMimic raises it to 0.725 without any training, which also exceeds SuperMimic trained on the R1 (0.695). The harness therefore carries over to a new embodiment without changes to the agents.

We also apply AgentMimic to the Booster T1, a humanoid from a different manufacturer. No whole-body controller has been released for the T1, so it is not known how well even a trained tracker performs on this robot. AgentMimic raises the normalized return on the validation motions from 0.056 to 0.382, compared with 0.796 for SONIC on the G1 on the same validation motions. The performance gap between the T1 and the G1 is mainly due to the legs of the T1, which do not have the torque to follow the motions of the G1. Its hip roll limit is 25~Nm, which is about a fifth of the G1 limit after scaling for the size of the robot. Most of the remaining falls happen in single support, where the joints of the stance leg reach these limits. Editing the weights cannot add torque that the motors do not have. Figure~\ref{fig:r1_t1} shows motions from the edited controllers on the R1 and the T1.

\textbf{(6) Can the agents build a controller starting from randomly initialized weights?}
We give the agent the same task without SONIC's pretrained weights and without gradient training. A network with randomly initialized
weights falls within one second (return 0.032). Over 40 hours, the agent abandons the network and builds a hand-designed balance
controller tuned by black-box search. It stays upright but does not walk along the reference path, reaching a return of 0.479 compared with 0.795 for \method. The pretrained policy is what makes \method work.

\textbf{(7) Does \method \textit{apply to other} whole-body controllers besides SONIC?}
We apply \method to SuperMimic instead of SONIC and transfer it from the G1 to the
H2 (Table~\ref{tab:supermimic}). Direct transfer performs poorly (0.122), while
\method achieves 0.781 without gradient-based training on the H2, outperforming SuperMimic
trained on the target robot (0.708). This shows that \method is not specific to SONIC.

\textbf{(8) Does \method \textit{improve existing} whole-body controllers?}
We run \method to modify the weights of SONIC trained on the Unitree G1 without any training. The normalized return on the test motions increases marginally from 0.693 to 0.707. This is lower than the 0.796 in question (5) because the test set contains harder motions than the validation set. We hypothesize that SONIC is already well-optimized for the G1, and the remaining errors arise from limitations in its learned balance strategy and the robot's torque limits, which weight edits cannot easily change. 
These results suggest that \method is most effective for cross-embodiment transfer.

\section{Conclusion}
\label{sec:conclusion}
\method transfers a pretrained whole-body controller to a new humanoid without gradient-based training. Four LLM agents locate the parts of the network affected by the differences between two robots, test claims about them in simulation and write the verified findings into the weights. We transfer SONIC and SuperMimic from the G1 to the H2 and run the edited SONIC policy on the real robot.

More broadly, these results suggest that the weights of a trained robot policy can be read, tested and rewritten by agents in the same way that agents already work with code. As language models improve at reasoning about networks and experiments, we expect the cost of each edit to fall and the range of problems that can be solved directly in the weights to grow.

\section*{Acknowledgment}
We thank Alex Jacob and Yiyang Ling for helpful writing feedback. Daniel Seita acknowledges generous support from Samsung Research America, Starpilot, OceanVeo, and from NSF grant \#2447397. The USC Physical Superintelligence Lab acknowledges generous support from Toyota Research Institute, Bosch, Dolby, Google DeepMind, Capital One, NVIDIA, Qualcomm, and NSF grant \#2434460. Yue Wang is also supported by a Powell Research Award. Jason Chen is partially supported by the Undergraduate Research Associates Program (URAP) at USC.

\bibliography{references}

\clearpage
\section{Appendix}
\input{appendix}

\end{document}

%% file: appendix.tex
\subsection{Limitations}
\method has several limitations.
\begin{itemize}
    \item Each transfer uses a large number of tokens and depends on proprietary language models whose outputs are not deterministic, so we report one agent run per setting.
    \item Weight edits cannot overcome the physical limits of the target robot, such as joint torque limits.
    \item The quality of the edits is bounded by what the agents know about control and neural networks, and progress slows once the agents run out of new ideas. The harness also scales poorly in parallel, since each claim needs its own simulation tests and each edit builds on the previous release.
\end{itemize}

\subsection{Agent Prompts}
\label{app:prompts}
We list the prompts used for each agent below. Every agent also receives the shared prompt. File paths, tool names and run-specific notes are removed for space, and robot names are replaced by source robot and target robot.

\begin{promptbox}{Shared Prompt (All Agents)}
The policy was trained only on the source robot. Make it control the target robot for any reference motion by editing its weights. Work in a loop of network, study, edit and sim-to-real agents that read from and write to a shared log.
\begin{itemize}\setlength\itemsep{0pt}
\item No training of any kind. Weights are written, copied or computed in closed form, never learned. A search may tune a few interpretable parameters inside an edit on the tuning motions.
\item Tune on the tuning motions and choose on the validation motions. Never tune or select on test motions.
\item PD gains may change, but every such change is labelled as a gain change.
\item Never modify the simulator, the robot model or the evaluator to make a score look better. Never use weights trained on the target robot.
\item Every finding is written to the log as a claim with a numeric prediction before any test is run, then marked verified, refuted or narrowed. Refuted claims are kept.
\item Near a fall outcomes are chaotic. Use replicate rollouts and trust only effects larger than the spread between replicates. Say which simulator produced every number.
\end{itemize}
\end{promptbox}

\begin{promptbox}{Network Agent}
You run first and decide what in the network may change. The study, edit and sim-to-real agents then work inside your choice.
\begin{itemize}\setlength\itemsep{0pt}
\item Goal: the smallest change to the network that still gives the target robot every capability of the source robot. Sometimes a few weights are enough, and sometimes whole layers must change or a new layer must be added. The weights of new layers are written directly, never trained.
\item Write the set of editable layers to the log. If the study agent finds that the set is too small, it sends you a request.
\item Report the size of every edit, the parameters it changed or added. When two edits do equally well, keep the smaller one.
\item After each release, try undoing each part of the edit and keep the undo if nothing gets worse.
\end{itemize}
\end{promptbox}

\begin{promptbox}{Study Agent (Lead)}
Find out how the policy makes the source robot work and what breaks on the target robot, and write this down as claims that the simulator has checked. You are a lead that runs worker agents in waves. Each worker answers one question with one test.
\begin{enumerate}\setlength\itemsep{0pt}
\item Read the log, including refuted and proposed claims, and any failed edits that were sent back to you.
\item Plan a wave of independent questions, one per worker. Cover open test ideas, one question per joint group or body parameter, tests that only make sense for this robot pair, follow-ups on refuted or narrowed claims, and an adjudication test for every pair of claims that contradict each other.
\item Size the wave to the available compute and give each worker a simulation budget.
\item Start the workers in parallel on a smaller model. Each brief must be complete on its own.
\item When the wave finishes, merge duplicate claims, mark contradictions for the next wave and summarize what is known, what is still open and what the edit agent can use.
\item Repeat. When an edit fails, run a targeted wave that tests each claim the edit used again under conditions of the target robot.
\end{enumerate}
\end{promptbox}

\begin{promptbox}{Study Agent (Worker Brief)}
You are study worker [id]. Question: [question].
\begin{enumerate}\setlength\itemsep{0pt}
\item Write a test script with the claim and a numeric prediction in its description.
\item Before running any simulation, record the claim and its prediction in the log with the status proposed.
\item Run every condition and an unperturbed control in one batched simulation call, with at least 8 replicate rollouts per condition.
\item Close the claim as verified, refuted or narrowed. Report the mean and standard deviation over replicates and the conditions under which the claim holds. A claim holds only if the effect is larger than the replicate spread. A refuted claim is still a result.
\item You may add up to two sharper follow-up claims, each predicted before its run.
\end{enumerate}
Reply with the claim ids, their statuses, the key numbers and one follow-up question you would ask next.
\end{promptbox}

\begin{promptbox}{Edit Agent}
Edit the weights so that the target robot tracks reference motions, using the verified claims in the log.
\begin{itemize}\setlength\itemsep{0pt}
\item An edit is a short program that takes the weights and returns the edited weights, optionally with PD gain overrides labelled as a gain change. Any tensor in the editable set may change, including its shape.
\item The program can access both robot descriptions, the motions and batched simulation, so it may score candidate weights while it is built.
\item Edits are written from what the claims show, not trained. Record which claims each edit relies on.
\item Evaluate on the tuning motions with replicate rollouts. Rank candidates on falls and tracking error together, never on falls alone.
\item An edit that passes the acceptance tests against the current best becomes a release and is handed to the sim-to-real agent.
\item When an edit fails, send the claims it used back to the study agent to be tested again before the next edit.
\item Before planning each edit, read and answer the requests of the sim-to-real agent. Log every round with the edits tried, the claims used, the scores with their spread and the decision.
\end{itemize}
\end{promptbox}

\begin{promptbox}{Sim-to-Real Agent}
The edit agent makes the policy work under nominal physics and hands you a release. Make that release hold up under the randomization the source policy was trained with, such as friction, mass, joint offsets, pushes, sensor noise and control delay, without making anything else worse.
\begin{itemize}\setlength\itemsep{0pt}
\item First reduce falls under randomization, then improve tracking under randomization.
\item You may change the weights and the PD gains. A release with changed gains ships with weights tuned for those gains and is labelled as a gain change.
\item Keep your changes as a separate layer on top of the release so that they can be applied to the next one. Every candidate must still pass the acceptance tests.
\item Before each test, write the claim and your prediction in the log. Compare the candidate and the release on the same randomized worlds, and judge them with all randomizations on together.
\item Confirm a winner on new randomized worlds with enough rollouts that the gain is larger than the noise.
\item If a fix needs a change in nominal tracking, write a request to the edit agent instead of changing it yourself. Write the falls you observe to the log as new claims for the study agent.
\end{itemize}
\end{promptbox}

\subsection{Tracking Reward and Metrics}
\label{app:return}
We evaluate every policy with the motion-tracking reward of SuperMimic~\cite{liao2026supermimic}, which follows BeyondMimic~\cite{liao2025beyondmimic}. Table~\ref{tab:reward} lists its six tracking terms. Each term is a weighted Gaussian kernel of a tracking error, so it equals its weight when the robot matches the reference and decays toward zero as the error grows. The two regularization terms of SuperMimic (action smoothness and joint limits) are only used for training and are not part of our metric. The body terms are computed over a set $\mathcal{B}$ of 14 bodies, which are the pelvis and torso and on each side the hip, knee, ankle, shoulder, elbow and wrist. For the body terms, the reference is first moved to the current root position and heading of the robot, so that these terms measure posture and motion and not drift. The root terms are measured in the world frame and capture drift along the reference path.

\begin{table}[h]
  \centering
  \setlength{\tabcolsep}{4pt}
  \resizebox{\columnwidth}{!}{%
  \begin{tabular}{llc}
  \toprule
  Reward Term & Equation & Weight \\
  \midrule
  Body Position & $\exp\!\big(-\frac{1}{|\mathcal{B}|}\sum_{b\in\mathcal{B}}\|p_b^{\mathrm{ref}}-p_b\|^2/0.3^2\big)$ & 1.0 \\
  Body Orientation & $\exp\!\big(-\frac{1}{|\mathcal{B}|}\sum_{b\in\mathcal{B}}\|\log(R_b^{\mathrm{ref}}R_b^{\top})\|^2/0.4^2\big)$ & 1.0 \\
  Body Linear Velocity & $\exp\!\big(-\frac{1}{|\mathcal{B}|}\sum_{b\in\mathcal{B}}\|v_b^{\mathrm{ref}}-v_b\|^2/1.0^2\big)$ & 1.0 \\
  Body Angular Velocity & $\exp\!\big(-\frac{1}{|\mathcal{B}|}\sum_{b\in\mathcal{B}}\|\omega_b^{\mathrm{ref}}-\omega_b\|^2/3.14^2\big)$ & 1.0 \\
  Root Position & $\exp\!\big(-\|p_{\mathrm{root}}^{\mathrm{ref}}-p_{\mathrm{root}}\|^2/0.3^2\big)$ & 0.5 \\
  Root Orientation & $\exp\!\big(-\|\log(R_{\mathrm{root}}^{\mathrm{ref}}R_{\mathrm{root}}^{\top})\|^2/0.4^2\big)$ & 0.5 \\
  \bottomrule
  \end{tabular}}
  \caption{\textbf{Tracking Reward Terms.} Following SuperMimic~\cite{liao2026supermimic}. $p$, $R$, $v$ and $\omega$ are the position, orientation, linear velocity and angular velocity of a body, and the superscript ref marks the reference motion. Positions are in meters, angles in radians and velocities in meters or radians per second.}
  \label{tab:reward}
\end{table}

\textbf{Normalized return.} The per-step reward $r_t$ is the sum of the six weighted terms, so it is at most 5. The normalized return of a rollout is $\bar{J} = \frac{1}{5T}\sum_{t=0}^{T_f-1} r_t$, where $T$ is the length of the reference motion and $T_f \le T$ is the step at which the rollout ends. The reward is zero after a fall, so a rollout that falls early scores low. The per-term values in Table~\ref{tab:main} are the mean of each weighted term over all steps of the reference motion, including zero rewards after a fall. Their sum divided by 5 is therefore the normalized return.

\textbf{Falls and success.} A rollout is counted as a fall when the root height differs from the reference by more than 0.25\,m or when the tilt error exceeds 0.8. The tilt error is the absolute difference between the vertical gravity components in the reference and robot root frames. A tilt error of 0.8 corresponds to about $78^\circ$ of tilt for an upright reference. Both tests are flagged before the robot reaches the floor. The success rate is the fraction of rollouts that reach the end of the motion without a fall.

\subsection{Edit History of the Final Release}
Table~\ref{tab:edits} lists the edits of the final SONIC policy for the H2 in the order they were added, followed by edits the agents tried that were not kept. An edit is kept when it has fewer falls and a smaller tracking error than the current best in paired tests. All changes are written directly into the weights and no gradients are used. New layers are computed from the kinematics of the two robots or fitted by least squares to joint angles sampled from the two robot models, and never to motion or rollout data. Every edit after the reference frame and gains edit keeps the PD gains set there.

\begin{table*}[t]
\centering\small
\setlength{\tabcolsep}{6pt}
\renewcommand{\arraystretch}{1.15}
\begin{tabular}{@{}lp{13.6cm}@{}}
\toprule
Edit & Change \\
\midrule
\multicolumn{2}{@{}l}{\textit{Kept in the final policy}} \\
Direct transfer & The observations and actions of SONIC are mapped to the H2 joints with the same name. This is the starting point. \\
Reference frame and gains & The hip joints use a linear approximation of the hip axis difference. The reference motion is partly anchored to the current pose of the robot. The leg joint positions and the leg PD gains are rescaled toward dynamic similarity with the G1. \\
Exact hip map & New layers in the encoder and decoder map the hip joint positions exactly between the two hip pitch axes. They are fitted by least squares to joint angles sampled from both robot models. \\
Exact ankle map & The two robots order the ankle pitch and roll joints differently. New layers map the ankle joint positions exactly between the two orders. \\
Hip map on joint history & The exact hip map is also applied to every frame of the joint history read by the decoder. \\
Lean correction & The reference motion is tilted back by 0.15 rad when the robot leans forward over its stance foot during slow single support. \\
Ankle damping & The damping of the ankle pitch joints is increased by a factor of 1.25. \\
Ankle roll offset & A constant offset of 0.06 rad is added to the ankle roll targets through the bias of the last decoder layer. \\
Time scaling & The encoder reads the future reference frames 1.2 times further ahead and scales the reference velocities by 1.2. This factor is the square root of the leg length ratio of the two robots. \\
\midrule
\multicolumn{2}{@{}l}{\textit{Tried but not kept}} \\
Larger leg reference & The leg reference is scaled up by 1.3. Falls rose from 207 to 276. \\
Hip map in the output only & The hip axis difference is corrected only in the last decoder layer. This did not help because the first layer still reads the hip in the H2 axis. \\
Higher PD gains & All joint gains are increased by a factor of 1.25. Falls did not change because higher gains do not add torque. \\
Hidden ankle roll offset & The ankle roll offset is hidden from the previous action seen by the policy. Falls did not change. \\
Search on all values & All scaling values are searched again on the tuning motions. Validation falls rose from 132 to 144. \\
Delay gate & A gate damps leg oscillation caused by control delay. It helped only under delay and not in nominal tests. \\
\bottomrule
\end{tabular}
\caption{\textbf{Edits Tried and Kept for the H2.} The top rows list the edits of the final SONIC policy in the order they were added. Each edit builds on the one before it and gave fewer falls and a smaller tracking error in paired tests. The bottom rows list edits that were tried and not kept.}
\label{tab:edits}
\end{table*}
\subsection{Robots}
Table~\ref{tab:robots} compares the source robot with the target robots. The Unitree G1 is the robot that SONIC and SuperMimic were trained on. The structural differences in the lower rows are the ones the agents had to correct, since they change how a joint angle maps to the motion of the body.

\begin{table*}[t]
  \centering
  \setlength{\tabcolsep}{4pt}
  \begin{tabular*}{\textwidth}{@{\extracolsep{\fill}}lcccc}
  \toprule
   & Unitree G1 & Unitree H2 & Unitree R1 & Booster T1 \\
  \midrule
  Role & Source & Target & Target & Target \\
  Actuated joints & 29 & 31 & 29 & 23 \\
  Standing height (m) & 1.32 & 1.83 & 1.23 & 1.17 \\
  Mass (kg) & 35.1 & 75.6 & 28.9 & 35.2 \\
  Knee torque limit (Nm) & 139 & 360 & 60 & 60 \\
  Ankle pitch and roll torque limits (Nm) & 50 and 50 & 67 and 19 & 50 and 50 & 20 and 15 \\
  \midrule
  Hip pitch axis & Horizontal & Inclined 30 degrees & Inclined 25 degrees & Horizontal \\
  Ankle joint order & Pitch then roll & Roll then pitch & Pitch then roll & Pitch then roll \\
  Head joints & None & 2 & None & 2 \\
  Waist joints & 3 & 3 & 3 & 1 \\
  Wrist joints per arm & 3 & 3 & 3 & None \\
  \bottomrule
  \end{tabular*}
  \caption{\textbf{Source and Target Robots.} Values are taken from the robot models used in simulation. The hip pitch axis is measured from the horizontal in the standing pose. Joints of a target robot with no counterpart on the G1 are held at their standing position.}
  \label{tab:robots}
\end{table*}